\documentclass[10pt,twocolumn,letterpaper]{article}

\usepackage{cvpr}              
 \usepackage{multirow}
 \usepackage{float}
\definecolor{cvprblue}{rgb}{0.21,0.49,0.74}
\usepackage[pagebackref,breaklinks,colorlinks,allcolors=cvprblue]{hyperref}

\newcommand{\qt}{\tilde{q}}
\usepackage{pifont}
\newcommand{\cmark}{\ding{51}}
\newcommand{\xmark}{\ding{55}}
\newcommand{\method}{EditPointer}  
\usepackage{xcolor}
\usepackage{colortbl}

\def\confName{CVPR}
\def\confYear{2027}

\title{Composed Document Image Retrieval via Edit-Localized Patch Prediction}

\author{
  Samyak Rawlekar$^{1*}$ \quad
  Yuanwei Wu$^{2\dagger}$ \quad
  Zhiyuan Ruan$^{2}$ \quad
  Paribesh Regmi$^{2}$ \\
  Pallav Patel$^{2}$ \quad
  Hongcheng Wang$^{2}$ \quad
  Narendra Ahuja$^{1}$ \\[0.6em]
  $^{1}$University of Illinois at Urbana-Champaign \qquad $^{2}$Amazon \\[0.3em]
  {\tt\small $^{1}$\{samyakr2,n-ahuja\}@illinois.edu \quad
  $^{2}$\{ywuvlms,ruanzhiy,paribesh,patpall,hongchw\}@amazon.com}
  }

\begin{document}
\maketitle

  {\renewcommand{\thefootnote}{}%
   \footnotetext{$^{*}$Work done while interning at Amazon. \quad
                 $^{\dagger}$Corresponding author.}}
\begin{abstract}

Composed image retrieval (CIR) uses a reference image and a short modification text to retrieve a target image. Existing CIR benchmarks pair separately collected images of natural scenes or fashion products, with text describing their differences. We study composed document image retrieval, where the target is a edited version of the reference, with page elements added, removed, replaced, moved, or restyled. We introduce CDocIR, the first benchmark for this setting, with 22,925 triplets, each containing a reference image, modification text, and a target image,  built from public documents across five classes. For evaluation, the galleries include same-source distractors with different edits, requiring methods to distinguish versions of the same document. On CDocIR, the reference image alone is a strong baseline, while text alone performs poorly but improves retrieval when paired with the reference. Benchmarking existing CIR methods and multimodal large language models (MLLMs) shows that methods combining the image and text into a single query embedding struggle to distinguish edited document versions. Building on these findings, we propose EditPointer, a baseline which uses the text to predict how each reference patch feature should change. An edit gate gives greater weight to patches with larger predicted changes, and relative-edit matching favors candidate patches that match the predicted features more closely than the original ones. With a frozen CLIP encoder and 1.84M trainable parameters, EditPointer achieves 60.1 R@1, exceeding the strongest trained CIR method and zero-shot MLLMs by 4.8 and 7.1 points, respectively. The gate also supports sparse scoring and post-hoc delta-consistency reranking, which reaches 62.3 R@1 with hubness correction.
\end{abstract}
    
\section{Introduction}
\label{sec:intro}

\begin{figure}[t]
  \centering
  \includegraphics[width=\linewidth]{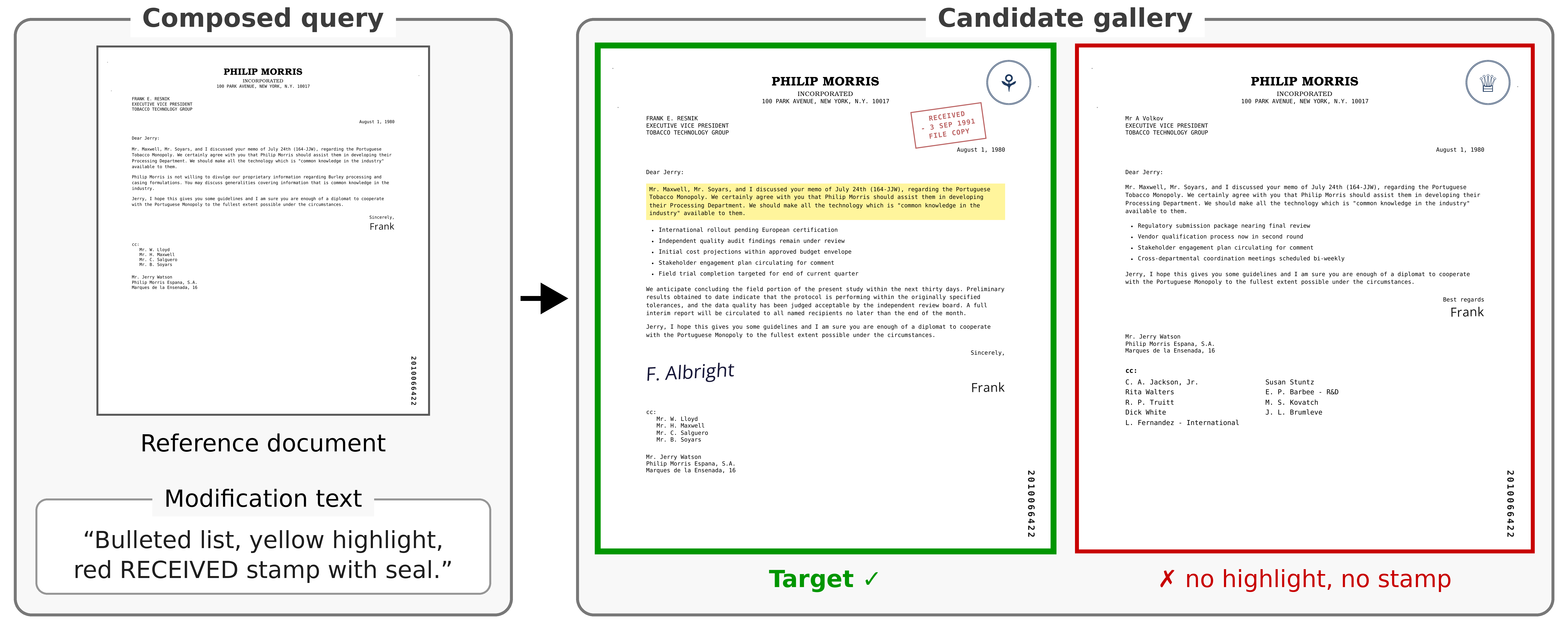}
  \caption{\textbf{Composed document image retrieval.} Given a reference document image and modification text, the target (green) contains the requested changes, while visually similar candidates (red) omit or mismatch them. Retrieval requires identifying the text-specified changes within largely shared document content.}
  \label{fig:teaser}
\end{figure}

Retrieving document images is challenging because relevant information can appear in text, page layouts, and visual elements such as tables and figures. Retrieval becomes even harder when a gallery contains multiple versions of the same document that share most of their content and layout. For example, a business letter may be revised and circulated several times, producing versions that differ only in details such as the presence of a bulleted list, a highlighted passage, or a stamp. An image of the original letter can help retrieve these versions, but distinguishing the desired version requires specifying the changes. Retrieving that version using text alone may require a detailed description of the letter’s content and appearance. A natural way to retrieve the desired version is to provide a reference document image for context and briefly describe the desired changes in text. In \Cref{fig:teaser}, a user could provide the original letter and ask for ``the version with a bulleted list, a highlighted passage, and a red \textsc{received} stamp.'' We call this setting composed document image retrieval, extending composed image retrieval~\cite{cirr} to the document domain.

Widely used CIR benchmarks pair separately collected images of natural scenes (CIRR~\cite{cirr}) or fashion products (FashionIQ~\cite{fashio_iq}), with text describing differences in objects, backgrounds, or garment attributes. We instead study a document setting in which the target is an edited version of the reference document, and the gallery contains other edited versions of that document. These edits add, remove, replace, move, or restyle page elements while preserving much of the document's content and visual structure (\cref{fig:teaser}). The reference image provides the document's content and layout, while the modification text specifies the changes that distinguish the target. Retrieval therefore requires finding these changes within largely shared content. These benchmarks do not evaluate this setting. Constructing such a benchmark requires reference-target pairs with controlled edits, text descriptions of the changes, and other edited versions of the same document as distractors.

We introduce CDocIR, a benchmark of 22,925 triplets (reference image, modification text, target image) across five document classes. We draw letters, memos, and emails from NL-DIR~\cite{nldir}, resumes from OpenSporks~\cite{opensporks_resumes_2024}, and SEC filings from EDGAR~\cite{sec_edgar}. For each source document, we use its existing HTML or reconstruct it from the scanned page. We apply controlled edits and render the original and edited pages as reference and target images. A multimodal large language model (MLLM) generates a short modification text describing a subset of edits, reflecting how a user might request a version through its most noticeable changes. For each validation and test query, we generate three same-source distractors using different edit combinations. Since the text describes only some of the applied edits, we audit the test set by checking whether an MLLM judge selects the target as the best match among the four candidates.

To characterize the challenges of CDocIR, our evaluation uses single-modality baselines, existing CIR methods, and multimodal models. We make three observations: (1) In contrast to CIRR, where image-only/text-only CLIP baselines achieve 6.9/21.8 R@1~\cite{searle}, we observe the opposite ordering on CDocIR (24.5/0.7 R@1). The reference alone provides a strong baseline, while text alone performs poorly because it describes the changes rather than the document itself. (2) Combining the two improves over image-only retrieval, showing that the text provides complementary information. (3) Methods that combine the reference image and modification text into a single query embedding struggle to distinguish edited versions of the same document. These findings motivate two design choices for our baseline: (i) use the modification text to guide what changes to look for, and (ii) preserve local visual features for matching.

Following these design choices, we propose EditPointer, a baseline that performs text-guided matching between local document features. Conditioned on the modification text, EditPointer predicts how each reference patch feature should change to satisfy the requested edit. The magnitude of this predicted change defines an edit gate $\delta$ that gives more weight to patches expected to change. For each predicted post-edit feature, we find the most similar patch feature in a candidate document and use their similarity as the local score. We introduce relative-edit matching to adjust this score, favoring candidate patches that are more similar to the predicted feature than to the reference feature. We aggregate these scores using $\delta$. During training, reference–target pixel differences supervise the gate, and a retrieval objective favors the target over other candidates.

The edit gate $\delta$ also supports sparse scoring. At inference, we keep the $M$ highest-weighted of the $L$ reference patches, reducing comparisons per candidate from $L \times L$ to $M \times L$ . A matched candidate patch gives a positive edit response when it is closer to the predicted post-edit feature than to the original reference feature. We introduce delta-consistency reranking (DCR), which measures spatial agreement between a candidate's positive edit responses and $\delta$. Before DCR, we penalize candidates scoring highly across unrelated queries using a hubness correction estimated offline from training queries alone.

With a frozen CLIP ViT-B/16 backbone and 1.84M trainable parameters, EditPointer achieves 60.1 R@1, outperforming the strongest evaluated trained CIR method by 4.8 points and the strongest zero-shot MLLM in the 2--8B parameters by 7.1 points. In a separate post-hoc evaluation, hubness correction followed by DCR improves R@1 from 60.0 to 62.3. Retaining 128 of the 784 reference patches reduces patch comparisons by $6.1\times$ and latency from 387.8 to 103.1\,ms on the test gallery, with a 2.3-point drop in R@1. Patch-level matching nevertheless remains more costly than global composition.

\smallskip\noindent\textbf{Our contributions are:}
\begin{itemize}\itemsep2pt

    \item We introduce CDocIR, the first benchmark for composed document image retrieval, with 22,925 triplets across five document classes. It pairs controlled document edits with modification text and evaluates retrieval against same-source distractors generated using different edits.

    \item We introduce EditPointer, a baseline that predicts text-conditioned changes to reference patch features and uses their magnitudes to gate local matching. Relative-edit matching favors candidate patches closer to the predicted features than to the originals. The gate also supports sparse scoring and delta-consistency reranking to check whether edit responses occur where changes are expected.

    \item With frozen CLIP encoders and 1.84M trainable parameters, EditPointer achieves 60.1 R@1, outperforming the strongest trained CIR method and zero-shot MLLM by 4.8 and 7.1 points, respectively. Sparse scoring provides a $3.8\times$ speedup with a 2.3-point R@1 drop. The post-hoc hubness correction followed by DCR reaches 62.3 R@1.

\end{itemize}

\section{Related Works}
\label{sec:related_works}

\textbf{Document Image Retrieval.} Document image retrieval (DIR) benchmarks emphasize retrieval using image queries \cite{kumar_img_ret,harley_img_ret} or using fine-grained text queries \cite{nldir}. Recent text-to-document methods encode page images directly with a VLM, using a single global embedding in DSE~\cite{dse} or patch-level vectors in ColPali~\cite{colpali}. However, their retrieval setups use text-only queries. Multimodal embedders, including VLM2Vec~\cite{vlm2vec}, GME~\cite{gme}, and Qwen3-VL-Embedding~\cite{qwen3}, support queries containing text, images, or both, but existing document retrieval benchmarks focus on text or image queries alone. We introduce CDocIR to study document retrieval with composed queries consisting of a reference document image and modification text.

\textbf{Composed Image Retrieval.} Composed image retrieval (CIR) retrieves a target image given a reference image and a modification text. Existing benchmarks cover fashion products (FashionIQ~\cite{fashio_iq}) and natural images (CIRR~\cite{cirr}). Early methods compose the inputs through text-conditioned gated residual updates to image features~\cite{tirg}. Later methods use pre-trained vision-language models (VLMs) such as CLIP~\cite{clip} and SigLIP-2~\cite{siglip}. CLIP4Cir~\cite{clip4cir} trains a combiner network that fuses the global CLIP features of the reference image and the text, while ConText-CIR~\cite{contextcir} adds region-level grounding supervision during training. Zero-shot methods avoid training on triplets. Pic2Word~\cite{pic2word} and SEARLE~\cite{searle} map the reference image to a pseudo-word token in the CLIP text space, while CIReVL~\cite{cirevl} and G-MIXER~\cite{gmixer} rely on text generated by large language models. However, these methods retrieve with global representations, even when spatial features are used during composition or training. In documents, shared page content can dominate a global embedding. We instead retain patch-level representations and predicts text-conditioned post-edit features for local matching.

\textbf{Late Interaction.} Late interaction retains token-level representations and aggregates each query token's maximum similarity to candidate tokens (MaxSim). ColBERT~\cite{colbert} matches query text tokens to passage tokens, while ColPali~\cite{colpali} matches query text tokens to document-image patches. We adapt local matching to composed document queries through text-conditioned patch updates, edit-gate weighting, and relative-edit scoring.
\section{CDocIR Benchmark}
\label{sec:dataset}

In this section, we define the task, describe CDocIR's generation pipeline, and summarize the dataset statistics.

\begin{figure}[t]
  \centering
  \includegraphics[width=\linewidth]{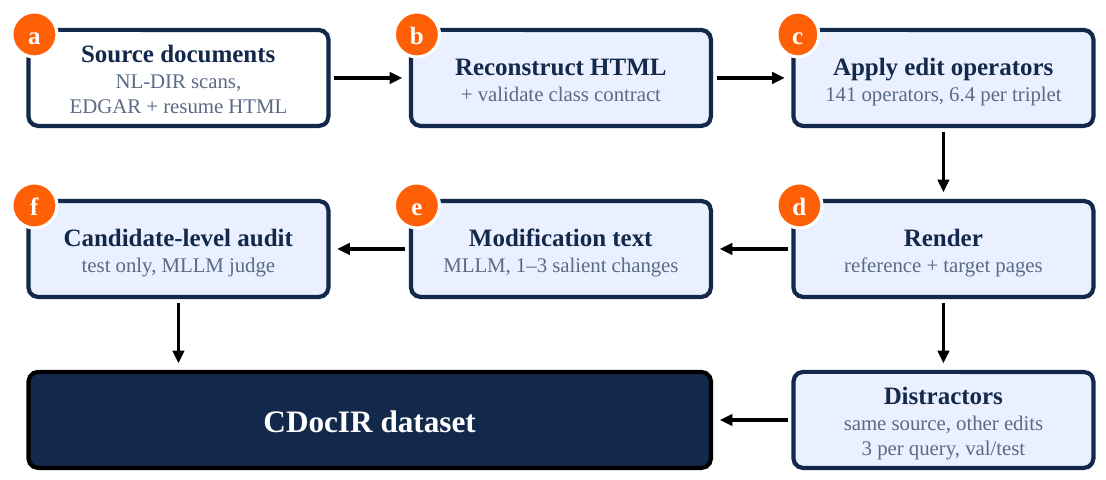}
  \caption{The six-stage CDocIR data generation pipeline.}
  \label{fig:pipeline}
\end{figure}


\noindent\textbf{Task Formulation.}
\label{sec:task}
Each datapoint is a triplet $(\mathcal{R},T,\mathcal{G})$, consisting of a reference document image $\mathcal{R}$, modification text $T$, and target document image $\mathcal{G}$. Given the query $(\mathcal{R},T)$, the task is to retrieve $\mathcal{G}$ from a gallery of document images. Each source document defines one triplet. To make the validation and test galleries more challenging, we add three same-source distractors per query. These distractors are generated by applying different edits to the same source document and are used only for evaluation, not training.

\begin{figure*}[t]
  \centering
  \includegraphics[width=0.92\linewidth]{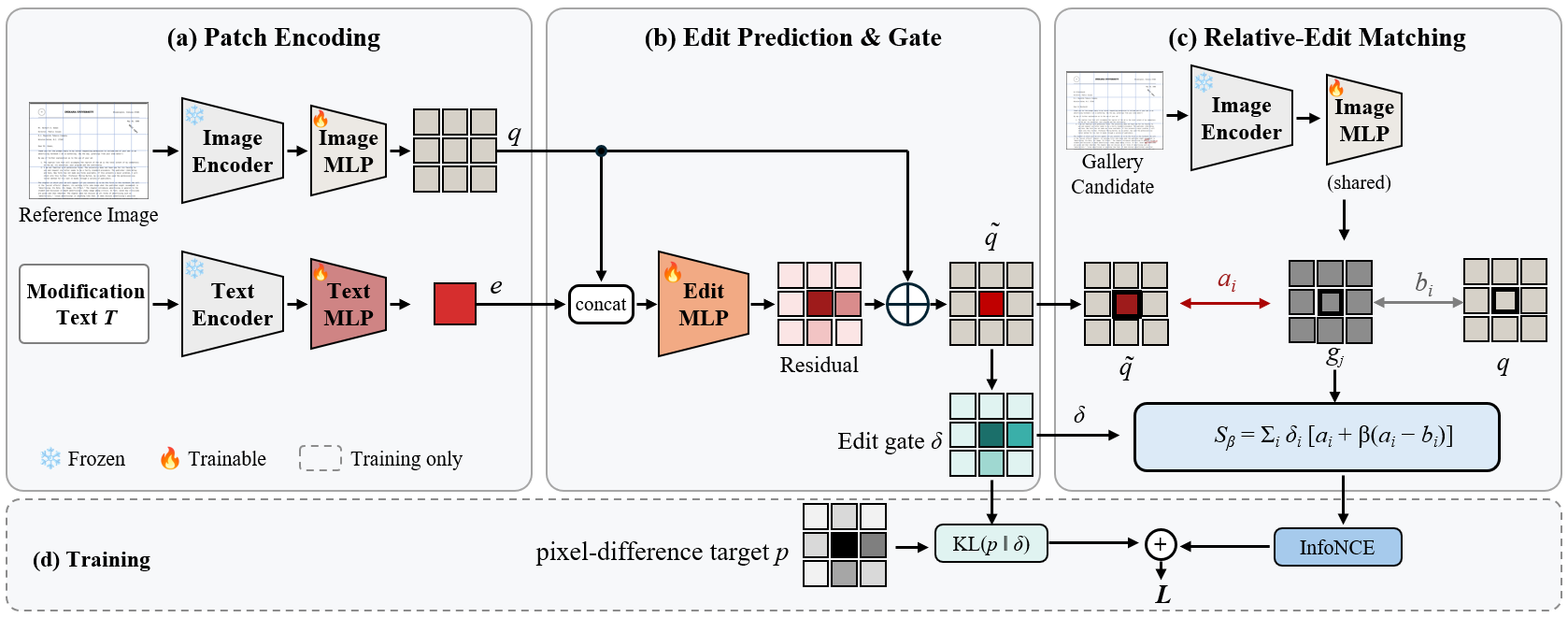}
  \caption{\textbf{\method\ Overview} Given a reference image and text, the encoders extract patch features $q$ and a text feature $e$. Conditioned on $e$, the \textsc{EditMLP} predicts post-edit patches $\qt$. Their change from $q$ defines the edit gate $\delta$, which gives greater weight to patches with larger predicted changes. Relative-edit matching then measures whether each candidate patch matches $\qt$ better than the corresponding original feature $q$. An InfoNCE retrieval loss trains the matching, while the reference-target pixel difference supervises the gate.}
  \label{fig:method}
\end{figure*}

\noindent\textbf{Generation Pipeline.}
\label{sec:pipeline}
Manually annotating document triplets is expensive: each triplet requires identifying two related documents and writing a modification text. We instead generate CDocIR programmatically by representing source documents in HTML and applying controlled edits. The pipeline has six stages (\Cref{fig:pipeline}):

\textbf{(a) Source selection.} Source documents are taken from three publicly available corpora: NL-DIR~\cite{nldir} provides the \texttt{letter}, \texttt{memo}, and \texttt{email} classes, the OpenSporks Resumes dataset~\cite{opensporks_resumes_2024} supplies \texttt{resume}, and SEC 10-K filings~\cite{sec_edgar} supply \texttt{edgar} documents.

\textbf{(b) HTML reconstruction \& validation.} SEC filings and resumes are already in HTML, but the NL-DIR sources are scanned images without structured markup. For these, a Qwen3-VL-235B \cite{qwen3} reconstructs the HTML from each page image, guided by per-class layout specifications. The reconstructed HTML is then checked against a per-class content contract (required elements and layout constraints), and pages that fail are dropped. This quality check ensures that edit operators always act on well-formed structure.

\textbf{(c) Edit operators.} We define 141 edit operators across the five classes, grouped into content, style, structural, and mixed edits that add, remove, replace, move, or restyle page elements. Each triplet applies a random subset of compatible operators (~6.4 operators).  Supp. Tables~\ref{tab:ops} and~\ref{tab:ops_list} provide per-class statistics and the full operator list, respectively.


\textbf{(d) Rendering \& quality check.} The reference and target HTML are rendered as images, and a quality check drops edits that are not visible. A triplet is dropped if the two images are too similar in pixels (SSIM $> \tau_{\mathrm{ssim}}$) or in CLIP space (cosine similarity $> \tau_{\mathrm{clip}}$), or if a structural edit does not change the page layout, measured by layout IoU.

\textbf{(e) Modification text generation.}
Given the reference and target images and the list of applied edits, Qwen3-VL-235B writes a short CIRR-style~\cite{cirr} modification text describing the target relative to the reference. To reflect practical retrieval, where users may remember only a subset of the changes, we ask the model to mention one to three salient changes rather than enumerate all applied edits. A second call further shortens the text to 11 words on average.

\textbf{(f) Candidate-level audit.} Because a partial description could also match a same-source distractor, we conduct a best-match audit among the four same-source candidates. For each test query, an LLM judge sees the reference, the text, and the candidates in random order, and selects the one that best matches the text. The judge selects the designated target in 97.2\% of queries. More details are in Supp. Sec.~\ref{supp_sec:audit}.
 

\noindent\textbf{Data Statistics.}
\label{sec:stats}
Table.~\ref{tab:stats} summarizes CDocIR, comprising $22{,}925$ triplets ($45{,}850$ reference and target images) across five classes, split $80/10/10$ into $18{,}285$ train, $2{,}269$ validation, and $2{,}371$ test. With three distractors for each validation and test query, the validation gallery contains $9{,}076$ images and the test gallery contains $9{,}484$.

\begin{table}[t]
\centering\small
\caption{\textbf{CDocIR statistics.} Triplets per class and split, and the mean number of edit operators applied per triplet. Same-source distractors are generated only for validation and test and are not included in the triplet counts.}
\begin{tabular*}{\columnwidth}{@{\extracolsep{\fill}}cccccc}
\toprule
\textbf{Class} & \textbf{Train} & \textbf{Val} & \textbf{Test} & \textbf{Total} & \textbf{Mean ops} \\
\midrule
\texttt{edgar}  & 3{,}177 & 410 & 438 & 4{,}025 & 5.4 \\
\texttt{email}  & 3{,}237 & 404 & 414 & 4{,}055 & 5.5 \\
\texttt{letter} & 5{,}890 & 716 & 733 & 7{,}339 & 6.7 \\
\texttt{memo}   & 3{,}995 & 496 & 538 & 5{,}029 & 6.2 \\
\texttt{resume} & 1{,}986 & 243 & 248 & 2{,}477 & 9.0 \\
\midrule
All & 18{,}285 & 2{,}269 & 2{,}371 & 22{,}925 & 6.4 \\
\bottomrule
\end{tabular*}
\label{tab:stats}
\end{table}

\section{Method}
\label{sec:method}

Given a query $(\mathcal{R},T)$, EditPointer uses $T$ to predict how each reference patch's feature should change. It then matches the predicted post-edit features against the patch features of each gallery candidate $\mathcal{G}$, giving more weight to reference patches with larger predicted changes. We build on a pre-trained CLIP ViT-B/16 with image encoder $f_{\mathrm{img}}$ and text encoder $f_{\mathrm{text}}$. Both encoders remain frozen,  and the three trainable MLPs contain 1.84M parameters in total.

As shown in ~\Cref{fig:method}, EditPointer has three main steps: \emph{(1)} patch prediction, which predicts the post-edit feature of each reference patch using $T$ (Sec.~\ref{sec:editmlp}), \emph{(2)} an edit gate $\delta$, which weights reference patches according to the magnitude of their predicted feature changes (Sec.~\ref{sec:gate}), and \emph{(3)} relative-edit matching, which measures how much better matched candidate patches agree with the predicted post-edit features than with the original reference features (Sec.~\ref{sec:matching}). We train the model with an InfoNCE loss and use the reference-target pixel difference to supervise the gate (Sec.~\ref{sec:training}). At inference, the same gate supports sparse scoring by retaining only the top-$M$ reference patches (Sec.~\ref{sec:sparse}). We also use it for delta-consistency reranking after an training-query hubness correction (Sec.~\ref{sec:dcr}).

\subsection{Text-conditioned patch features}
\label{sec:editmlp}
The frozen image encoder $f_{\mathrm{img}}$ produces $L$ patch tokens for the reference and target images. A shared Image-MLP projects frozen CLIP patch tokens to reference features $q_i$ and target features $g_j$ in $\mathbb{R}^{d}$.  A Text-MLP projects $f_{\mathrm{text}}(T)$ to $e \in \mathbb{R}^{d}$. Given $q_i$ and $e$, \textsc{EditMLP} predicts a residual update to the reference feature. Adding this update and normalizing gives the predicted post-edit feature $\qt_i$
\begin{equation}
  \qt_i \;=\; \mathrm{normalize}\!\big(q_i + \textsc{EditMLP}([\,q_i;\,e\,])\big).
  \label{eq:edited-patch}
\end{equation}
%
The residual connection allows features of patches unaffected by the edit to stay close to their original values ($q_i$). The magnitude of the predicted change at each patch determines its edit gate weight.


\subsection{Edit gate}
\label{sec:gate}
For each reference patch $i$, we measure the magnitude of its predicted feature change as $d_i = \lVert \qt_i - q_i \rVert$. We define the edit gate $\delta$ by applying a softmax across the $L$ patches,
\begin{equation}
  \delta_i = \frac{\exp(d_i / \tau_\delta)}
                  {\sum_{k=1}^{L} \exp(d_k / \tau_\delta)}.
  \label{eq:delta}
\end{equation}
Patches with larger predicted changes receive more weight. Here, the temperature $\tau_\delta$ controls how sharply the weight concentrates on the patches with the largest change.

\subsection{Relative-edit matching}
\label{sec:matching}
For a candidate with patch features $\{g_j\}_{j=1}^{L}$, each post-edit patch feature $\qt_i$, finds its best-matching candidate patch:
\begin{equation}
  j_i^*=\arg\max_j\langle\qt_i,g_j\rangle,\qquad
  a_i=\langle\qt_i,g_{j_i^*}\rangle
  \label{eq:edited-match}
\end{equation}
Here $a_i$ measures how well the candidate patch matches the predicted post-edit feature. However, when much of the content is unchanged, $a_i$ can remain high by matching content shared with the reference, even if the candidate does not exhibit the predicted edit. Such a match provides little evidence for distinguishing the target. We therefore compare the same candidate patch with the reference feature $q_i$:
\begin{equation}
  b_i=\langle q_i,g_{j_i^*}\rangle,\qquad r_i=a_i-b_i .
  \label{eq:edit-response}
\end{equation}
A positive $r_i$ means the candidate patch is closer to the edited appearance than to the original one. The final retrieval score is:
\begin{equation}
S_\beta(\mathcal{R},T,\mathcal{G})=\sum_{i=1}^{L}\delta_i\,(a_i+\beta\,r_i).
  \label{eq:relative-score}
\end{equation}
The first term measures how well the candidate matches the predicted post-edit features, and the second measures whether it matches them better than the original reference features. The gate $\delta$ weights both terms toward the patches expected to change.

\subsection{Training objective}
\label{sec:training}
For each query, we train EditPointer to score its target above the other targets in the same batch, using an InfoNCE loss on the pairwise scores $S_\beta$. These in-batch negatives come from other source documents. InfoNCE supervises ranking but does not directly supervise which patches changed, so we also align $\delta$ with a patch-level distribution $p$ of reference--target pixel differences:
\begin{equation}
  \mathcal{L} \;=\; \underbrace{\mathrm{InfoNCE}(S_\beta)}_{\text{retrieval}}
  \;+\; \lambda\;\underbrace{\mathrm{KL}\!\big(p \,\Vert\, \delta\big)}_{\text{edit anchor}} .
  \label{eq:loss}
\end{equation}
Here $\lambda$ controls the strength of the localization supervision. We compute $p$ by blurring the grayscale pixel difference, average-pooling it onto the $28\times28$ patch grid ($L=784$), and sharpening it with a label temperature $T_\ell$:
\begin{equation}
\begin{aligned}
  \tilde{p} &\;=\; \mathrm{AvgPool}_{28\times28}\!\big(\mathrm{blur}(\mathrm{gray}(\lvert \mathcal{R}-\mathcal{G}\rvert))\big), \\
  p &\;=\; \mathrm{normalize}\!\big((\tilde{p}+\varepsilon)^{1/T_\ell}\big).
\end{aligned}
\label{eq:pixmask}
\end{equation}
Normalization makes $p$ sum to one. Computed from the full reference-target difference, $p$ includes visible changes omitted from the modification text and serves as a localization anchor rather than a text-grounding label. We use $p$ only during training, at inference, $\delta$ is predicted from the reference image and modification text alone.

\subsection{Edit-guided sparse scoring}
\label{sec:sparse}
Scoring compares each of the $L$ reference patches with all $L$ candidate patches, requiring $L\times L$ patch comparisons per candidate. We reduce this cost by selecting the $M$ reference patches with the highest gate weights $\delta_i$, reducing the comparisons to $M\times L$.
Let $\mathcal{I}_M=\operatorname{Top}_M(\delta)$ denote the indices of the selected reference patches. We renormalize their gate weights to sum to one and compute
\begin{equation}
  S_{\beta,M}
  =\sum_{i\in\mathcal{I}_M}
  \frac{\delta_i}{\sum_{k\in\mathcal{I}_M}\delta_k}
  \big[a_i+\beta(a_i-b_i)\big]
  \label{eq:sparse-score}
\end{equation}
$M=L$ recovers ~\cref{eq:relative-score}. Only reference patches are pruned. The gallery representation is unchanged, and $M$ can be selected at inference without retraining.

\subsection{Delta-consistency reranking}
\label{sec:dcr}
%
The retrieval score (\cref{eq:relative-score}) already weights patch responses using the edit gate. However, a very strong response at one patch can compensate for weak responses at other patches where changes are expected. Delta-consistency reranking (DCR) measures how well the positive response pattern, $r_i^+=\max(r_i,0)$, aligns with the gate using cosine similarity.
\begin{equation}
C(\mathcal{R},T,\mathcal{G})=\frac{\langle\delta,r^+\rangle}{\lVert\delta\rVert_2\,\lVert r^+\rVert_2+\varepsilon}.
  \label{eq:dcr}
\end{equation}
We retain positive responses because a negative response is not evidence for the predicted edit. Cosine similarity measures the agreement between the two spatial patterns, without rewarding response magnitude again, which the retrieval score already captures.

Before applying DCR, we correct for candidate-specific hubness: some gallery candidates receive high scores for many unrelated queries. Following query-bank normalization~\cite{qbnorm}, we estimate this bias by scoring a bank of training queries against every gallery candidate. Let $\mathcal{Q}_{\mathrm{train}}$ denote this query bank and $S_{bc}$ the score of training query $b$ for candidate $c$. For each candidate, we average its $k_h$ highest scores across the query bank and subtract the resulting bias from its retrieval score:
\begin{equation}
\begin{gathered}
h_c = \operatorname{MeanTop}_{k_h}
\{S_{bc}:b\in\mathcal{Q}_{\mathrm{train}}\},\\
S^{\mathrm{hub}}_{nc}=S_{nc}-\mu h_c,
\end{gathered}
\label{eq:hubness}
\end{equation}
where $S_{nc}$ is the score of evaluation query $n$ for candidate $c$. Each candidate has its own $h_c$, computed offline from training queries and fixed across all evaluation queries. We then rerank the top-$K$ candidates under $S^{\mathrm{hub}}$ by combining their corrected retrieval and DCR scores:
\begin{equation}
S^{\mathrm{post}}_{nc}
=
z_n\!\big(S^{\mathrm{hub}}_{nc}\big)
+
\eta\,z_n\!\big(C_{nc}\big),
\label{eq:posthoc}
\end{equation}
where $z_n$ subtracts the mean and divides by the standard deviation over the top-$K$ candidates for query $n$, allowing scores with different scales to be combined. Candidates outside the shortlist retain their order.
\section{Experiments}
\label{sec:results}

\begin{figure*}[t]
    \centering
    \begin{subfigure}[b]{0.30\linewidth}
        \centering
        \includegraphics[width=\textwidth]{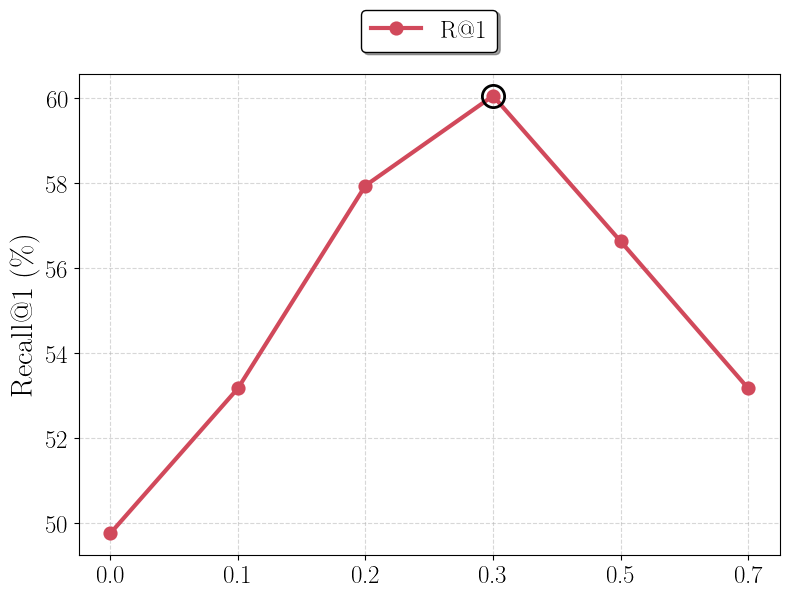}
        \caption{Relative-score weight}
        \label{fig:beta}
    \end{subfigure}
    \hfill
    \begin{subfigure}[b]{0.38\linewidth}
        \centering
        \includegraphics[width=\textwidth]{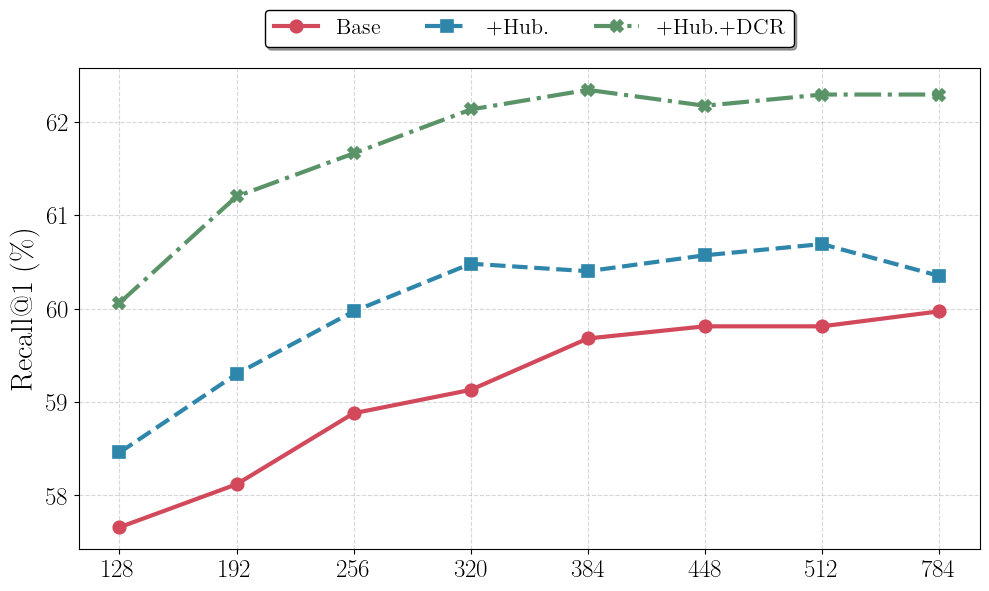}
        \caption{Budget ($M$)}
        \label{fig:m_patches}
    \end{subfigure}
    \hfill
    \begin{subfigure}[b]{0.30\linewidth}
        \centering
        \includegraphics[width=\textwidth]{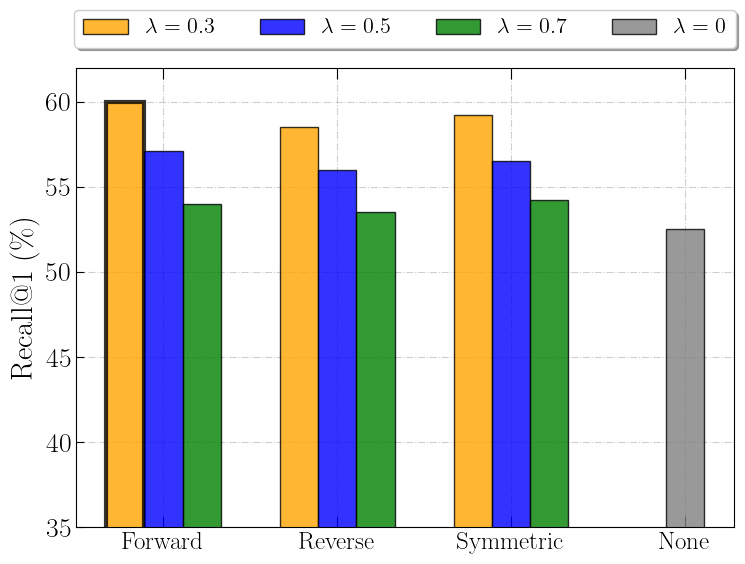}
        \caption{Edit Anchor}
        \label{fig:kl}
    \end{subfigure}
    \caption{\textbf{Ablations of relative-edit matching, patch budget and reranking, and edit-anchor supervision.} (a) Increasing $\beta$ from $0$ to $0.3$ improves R@1 from $49.77$ to $60.06$, showing that moderate relative-score weighting helps distinguish the target from other high-ranking candidates. (b) Retaining the top-$M$ reference patches under $\delta$ reduces the matching budget. Candidate hubness is estimated offline using all training queries, without access to validation or test queries. On the reranking run, dense R@1 changes from $60$ to $60.35$ after hubness correction and to $62.29$ after DCR. With $M=128$, the complete post-hoc procedure reaches $60.06$ R@1.  (c) Removing the edit anchor lowers R@1 to $52.51$. Forward KL performs best across the tested directions and weights, reaching $60.06$ at $\lambda=0.3$.}
    \label{fig:combined_plots}
\end{figure*}

\subsection{Dataset and metric}
All results are report on the CDocIR test split. Following standard CIR practice, we report Recall@$k$ (R@$k$) for $k\in\{1,5,10\}$, the percentage of queries whose target is ranked in the top $k$. We report R@$k$ over all queries and per document class.

\subsection{Implementation details}
\noindent\textbf{Architecture.} Unless noted, the image backbone is a frozen OpenAI CLIP ViT-B/16 \cite{clip} at $448$px, held constant across all CLIP-based methods. Our model adds three MLPs on the frozen $512$-d features: an Image-MLP shared by reference and candidate patches, a Text-MLP, and the \textsc{EditMLP} that predicts the post-edit patch residual. The Image-MLP and Text-MLP are \texttt{[Linear}$\to$\texttt{BatchNorm}$\to$\texttt{ReLU}$\to$\texttt{Linear]} blocks ($512\!\to\!512\!\to\!512$) followed by $\ell_2$ normalization. The \textsc{EditMLP} uses the same block on the concatenated patch and text features ($1024\!\to\!512\!\to\!512$). Its output layer is zero-initialized, so training starts with $\qt_i=q_i$. The three MLPs have $1.84$M trainable parameters in total.

\noindent\textbf{Training.} We train with AdamW (learning rate $10^{-4}$, weight decay $10^{-2}$) for $10$ epochs with batch size $128$. The InfoNCE temperature is $\tau=0.05$, the gate temperature is $\tau_\delta=0.1$, and the relative-score weight is $\beta=0.3$. The pixel anchor uses forward KL with weight $\lambda=0.3$ and label temperature $T_\ell=0.7$. We select $\beta$, $\lambda$, and the training epoch on the validation set of CDocIR.

\noindent\textbf{Post-hoc reranking.}
We estimate candidate hubness using all $18{,}285$ CDocIR training queries, scored offline against the validation or test gallery. We jointly select the patch budget $M$, hubness parameters $k_h$ and $\mu$, and DCR weight $\eta$ on validation. This gives $M=784$, $k_h=20$, $\mu=0.5$, and $\eta=0.15$. We freeze these values and evaluate on test.

\noindent\textbf{Baselines.} We compare against four families: (i) single-modality baselines (text only, image only), (ii) training-free composition (score fusion, CIReVL\cite{cirevl}, G-MIXER\cite{gmixer}), (iii) zero-shot encoders (SigLIP-2\cite{siglip}, GME-Qwen2-VL-7B \cite{gme}, Qwen3-VL-Embedding \cite{qwen3} 2B/8B), and (iv) trained composition, namely CLIP4CIR\cite{clip4cir} at full size ($37.8$M) and parameter-matched ($1.84$M), and ConText-CIR\cite{contextcir}. All trained baselines use the same CDocIR training triplets as EditPointer and do not use same-source distractors during training.

  \begin{table}[t]
  \centering
  \small
  \caption{\textbf{Retrieval results on CDocIR.} We compare EditPointer with single-modality, training-free composition, zero-shot document and MLLM encoder, and trained CIR baselines on the five-class test set with 9,484 gallery candidates. We report R@1, R@5, and R@10 (\%). Trainable parameters exclude frozen encoders. The best results are in \textbf{bold} and the second-best are underlined.}
  \setlength{\tabcolsep}{4pt}
  \renewcommand{\arraystretch}{1.05}
  \resizebox{\columnwidth}{!}{%
  \begin{tabular}{lccrrr}
    \toprule
    Method & Trainable & Encoder & R@1 & R@5 & R@10 \\
    \midrule
    \multicolumn{6}{l}{\emph{Single-modality}}\\
    \rowcolor{lightgray!45} \quad text only            & -- & CLIP-B/16 & 0.67  & 1.64  & 2.49  \\
    \quad image only (CLS)     & -- & CLIP-B/16 & 24.46 & 59.55 & 65.46 \\
    \midrule
    \multicolumn{6}{l}{\emph{Training-free composition}}\\
    \rowcolor{lightgray!45}\quad  CIReVL               & -- & CLIP-B/16   & 0.84  & 2.53  & 3.67  \\
    \quad G-MIXER              & -- & CLIP-B/16   & 11.47 & 27.63 & 34.92 \\
    \rowcolor{lightgray!45}\quad score fusion         & -- & CLIP-B/16   & 30.11 & 62.93 & 67.95 \\
    \midrule
    \multicolumn{6}{l}{\emph{Doc / MLLM encoders (zero-shot)}}\\
    \rowcolor{lightgray!45}\quad SigLIP-2 SO400M (fusion)  & -- & SigLIP2-1.1B & 32.69 & 88.36 & \underline{92.32} \\
    \quad SigLIP-2 SO400M (image)   & -- & SigLIP2-1.1B & 24.88 & 87.85 & 91.61 \\
    \rowcolor{lightgray!45}\quad GME-Qwen2-VL-7B      & -- & GME-7B      & 36.27 & 83.47 & 87.30 \\
    \quad Qwen3-VL-Emb-2B      & -- & Qwen3-VL-2B & 48.92 & 85.32 & 89.50 \\
    \rowcolor{lightgray!45}\quad Qwen3-VL-Emb-8B      & -- & Qwen3-VL-8B & 52.97 & 85.45 & 89.46 \\
    \midrule
    \multicolumn{6}{l}{\emph{Trained composition (@448)}}\\
    \rowcolor{lightgray!45}\quad CLIP4Cir (matched)      & 1.84M  & CLIP-B/16 & 36.23 & 78.32 & 83.30 \\
    \quad CLIP4Cir (full)         & 37.8M  & CLIP-B/16 & 48.50 & \underline{88.40} & 91.69 \\
    \rowcolor{lightgray!45}\quad ConText-CIR             & 29.5M  & CLIP-B/16 & \underline{55.29} & 81.32 & 87.94 \\
    \midrule
\rowcolor{orange!35} \quad \textbf{Ours}
                                & \textbf{1.84M} & CLIP-B/16
                                & \textbf{60.06} & \textbf{89.71} & \textbf{93.42} \\
    \bottomrule
  \end{tabular}}
  \label{tab:main}
\end{table}

\subsection{Results}
In \Cref{tab:main}. we report comparison of our EditPointer with four families of existing methods.

\noindent\textbf{(i) Single-modality baselines.} Both baselines query with frozen CLIP embeddings. Text alone is near zero ($0.7$\,R@1), as expected, since the modification text describes only the change and not the document to retrieve. The reference image alone is far stronger ($24.5$), since the target is an edited copy of the reference.

\noindent\textbf{(ii) Training-free composition.} Combining the image and text frozen CLIP embeddings, score fusion reaches $30.1$, a $5.7$-point gain over the image baseline ($24.5$). The text therefore adds information the image alone does not capture. CIReVL and G-MIXER reach only $0.8$ and $11.5$, below the image baseline. Both rely on MLLM generated captions, which lose the page details that identify the target.

\noindent\textbf{(iii) Zero-shot embedders.} Scoring the composed query with larger pretrained encoders improves performance. SigLIP-2 reaches $32.7$, and the MLLM models reach $48.9$ (Qwen3-VL-2B) and $53.0$ (Qwen3-VL-8B).

\noindent\textbf{(iv) Trained composition.} The $37.8$M CLIP4Cir reaches $48.5$, dropping to $36.2$ with our matched $1.84$M paramters. ConText-CIR is strongest trained baseline at $55.3$.

\noindent\textbf{EditPointer (ours).} reaches $60.1$\,R@1. It outperforms the strongest trained baseline, ConText-CIR, by $4.8$ points, the full CLIP4Cir combiner by $11.6$, and the strongest zero-shot embedder, Qwen3-VL-Emb-8B, by $7.1$.

\noindent\textbf{Per-class results}
\Cref{tab:perclass}. shows the per-class R@1. EditPointer is best overall and on four of the five classes, ahead of the best baseline in each by $5$--$7$ points: \texttt{resume} $+6.9$, \texttt{email} $+5.3$, \texttt{edgar} $+5.3$, and \texttt{memo} $+5.0$. On \texttt{letter}, Qwen3-VL-Emb outperforms EditPointer. Because 83\% of letter queries specify the text to add (\eg, a company name in a new letterhead), reading that text may help the model distinguish versions of the same letter.

\begin{table}[t]
    \centering
    \small
    \caption{\textbf{Per-class retrieval results on CDocIR.} We report R@1 (\%) for queries from each document class and across the full test set (``all''), using the test gallery of 9,484-candidates. The best results are in \textbf{bold} and the second-best are underlined.}
    \setlength{\tabcolsep}{3.2pt}
    \renewcommand{\arraystretch}{1.05}
    \resizebox{0.95\columnwidth}{!}{%
    \begin{tabular}{lrrrrrr}
      \toprule
      Method & edgar & email & letter & memo & resume & \textbf{all} \\
      \midrule
      \rowcolor{lightgray!45} text only            & 0.46  & 0.00  & 0.95  & 0.56  & 1.61  & 0.67  \\
      image only (CLS)     & 37.44 & 13.29 & 20.33 & 19.14 & 43.95 & 24.46 \\
      \rowcolor{lightgray!45} score fusion         & 39.95 & 15.70 & 29.33 & 24.91 & 50.40 & 30.11 \\
      \midrule
      SigLIP-2 SO400M      & 33.33 & 26.09 & 30.42 & 35.32 & 43.55 & 32.69 \\
      \rowcolor{lightgray!45} GME-Qwen2-VL-7B      & 39.95 & 30.43 & 38.88 & 33.27 & 38.31 & 36.27 \\
      Qwen3-VL-Emb-2B      & 34.47 & 40.10 & 58.94 & 46.47 & 64.92 & 48.92 \\
      \rowcolor{lightgray!45} Qwen3-VL-Emb-8B      & 34.47 & 39.37 & \textbf{62.35} & 56.69 & 72.58 & 52.97 \\
      \midrule
      CLIP4Cir (matched, 1.84M) & 40.87 & 20.77 & 31.38 & 29.93 & 81.85 & 36.23 \\
      \rowcolor{lightgray!45}CLIP4Cir (full, 37.8M)    & \underline{50.00} & 32.37 & 45.29 & 46.47 & \underline{86.69} & 48.50 \\
      ConText-CIR               & 40.64 & \underline{43.24} & \underline{60.57} & \underline{60.22} & 75.00 & \underline{55.29} \\
      \midrule \rowcolor{orange!35}\textbf{Ours} (1.84M) & \textbf{55.25} & \textbf{48.55} & 54.30 & \textbf{65.24} &
  \textbf{93.55} & \textbf{60.06} \\
      \bottomrule
    \end{tabular}}
    \label{tab:perclass}
  \end{table}

\section{Analysis}
\label{sec:analysis_main}

\noindent\textbf{Post-edit features and edit gate.} Here we ablate the post-edit patch features ($\qt$) and the edit gate ($\delta$). As shown in ~\Cref{tab:components}, under uniform MaxSim late interaction ($1/L$ patch weights), replacing the original features $q$ with $\qt$ improves R@1 from $29.1$ to $52.6$. Applying $\delta$ raises R@1 to $31.6$ with $q$ and to $60.1$ with $\qt$. The gain from gating $\qt$ suggests that the two components are complementary. With the text of another same-class query used for $\qt$ only, R@1 falls from $60.1$ to $28.7$, below $q$ with $\delta$ ($31.6$), so the gain from $\qt$ depends on the specific text.

\begin{table}[t]
  \centering
  \small
  \caption{\textbf{Ablation of post-edit features and the edit gate.} We compare matching the original reference features $q$ or predicted post-edit features $\qt$, using uniform patch weights or the predicted edit gate $\delta$. When matching $q$ with $\delta$, \textsc{EditMLP} predicts $\qt$ only to compute the gate. Combining $\qt$ and $\delta$ performs best, showing their complementary contributions to retrieval.}
  \setlength{\tabcolsep}{5pt}
  \renewcommand{\arraystretch}{1.05}
  \resizebox{0.95\columnwidth}{!}{%
  \begin{tabular}{llrrr}
    \toprule
    Matched patches & Patch weights & R@1 & R@5 & R@10 \\
    \midrule
    \rowcolor{lightgray!45}Original $q$       & uniform $1/L$    & 29.14 & 68.54 & 73.89 \\
    Edited $\qt$       & uniform $1/L$    & 52.59 & 86.12 & 89.46 \\
    \rowcolor{lightgray!45}Original $q$       & learned $\delta$ & 31.59 & 75.07 & 80.30 \\
    Edited $\qt$       & learned $\delta$ & \textbf{60.06} & \textbf{89.71} & \textbf{93.42} \\
    \bottomrule
  \end{tabular}}
  \label{tab:components}
\end{table}

\begin{figure*}[t]
  \centering
  \includegraphics[width=0.98\linewidth]{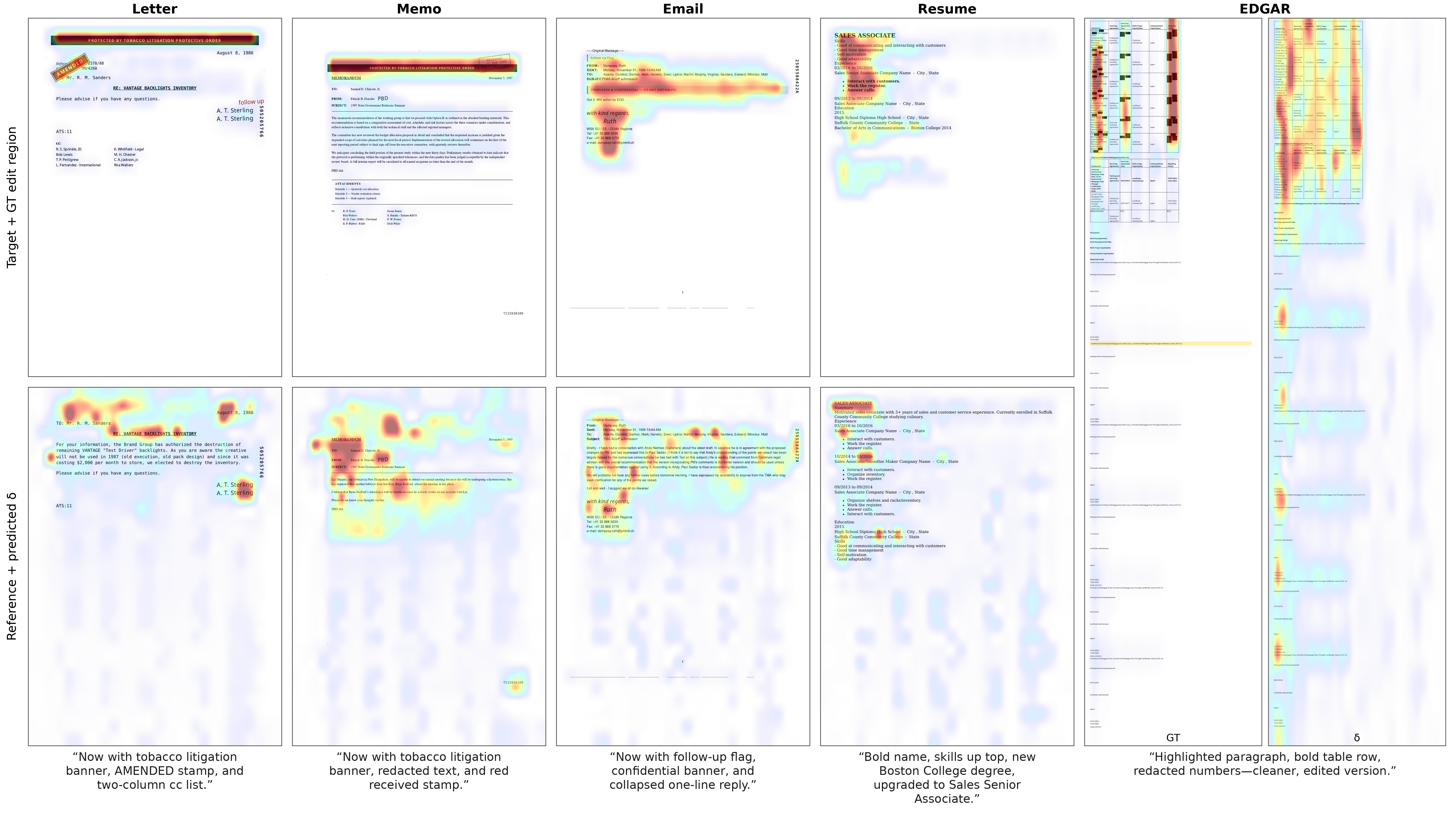}
  \caption{\textbf{Edit-gate visualization.} For one test query from each document class, we show the the pixel-difference map $p$ on the target (top), and the predicted edit gate $\delta$ on the reference (bottom). For \texttt{edgar}, the images are shown side by side.}
  \label{fig:viz}
\end{figure*}

\noindent\textbf{Edit-guided sparse scoring.} We evaluate whether the edit gate $\delta$ can reduce the cost of patch matching while maintaining retrieval accuracy. We retain the $M$ reference patches with the highest gate weights and match each against all $L=784$ patches of every candidate (~\cref{eq:sparse-score}). This reduces the number of comparisons per candidate from $L^2$ to $ML$. As shown in ~\cref{tab:topm}, retaining $M=384$ reference patches gives a $1.8\times$ speedup over dense EditPointer with only a $0.2$-point drop in R@1. At $M=128$, latency decreases from 387.8 to 103.1\,ms, while R@1 drops by 2.3 points.

\noindent\textbf{Relative-score weight.} We vary $\beta$ to measure the contribution of the relative term $r_i$ in \cref{eq:relative-score}, keeping all other settings fixed. As shown in \cref{fig:combined_plots}(a), increasing $\beta$ from $0$ to $0.3$ improves R@1 by 10.3 points, while R@5 and R@10 change little. Larger values reduce R@1. This suggests that moderate relative-score weighting helps distinguish the target from other high-ranking candidates (Supp. \cref{supp_sec:ablation})

\begin{table}[t]
  \centering
  \small
    \caption{\textbf{Edit-guided sparse scoring.} We retain $M$ of the $L=784$ reference patches with the highest gate weights. Recall is reported in \%, and Q/s denotes queries per second. $^\dagger$Single-query end-to-end speedup over dense EditPointer, measured from preprocessed inputs through query encoding, composition, gallery search, and ranking. Gallery representations are encoded offline.}
  \setlength{\tabcolsep}{5pt}
  \renewcommand{\arraystretch}{1.05}
  \resizebox{0.95\columnwidth}{!}{%
  \begin{tabular}{lrrrrr}
    \toprule
    Patches & R@1 & R@5 & R@10 & Speedup$^\dagger$ & Q/s \\
    \midrule
    \rowcolor{lightgray!45}$M=L$ (dense) & \textbf{60.06} & 89.71 & \textbf{93.42} & $1.0\times$ & 2.58 \\
    $M=512$       & 59.85 & \textbf{89.75} & 93.34 & $1.5\times$ & 3.74 \\
    \rowcolor{lightgray!45}$M=384$       & 59.85 & \textbf{89.75} & 93.38 & $1.8\times$ & 4.60 \\
    $M=128$       & 57.74 & 89.50 & 93.42 & $3.8\times$ & 9.70 \\
    \bottomrule
  \end{tabular}}
  \label{tab:topm}
\end{table}
\noindent\textbf{Edit-anchor objective.} The direction of the KL anchor in \cref{eq:loss} decides which errors of $\delta$ it penalizes. Forward KL, $\mathrm{KL}(p\,\Vert\,\delta)$, penalizes missing changed patches, while reverse KL, $\mathrm{KL}(\delta\,\Vert\,p)$, penalizes weight on unchanged ones. To test whether the anchor helps and which direction better supervises the gate, we train without the anchor ($\lambda=0$) and with forward, reverse, and bidirectional KL (forward KL plus a reverse term whose weight decays from $0.3$ to $0.05$) at $\lambda\in\{0.3,0.5,0.7\}$, all with $\beta=0.3$. As shown in \cref{fig:combined_plots}(c), removing the anchor lowers R@1 from $60.1$ to $52.5$. At $\lambda=0.3$, the R@1 for forward KL is $60.1$, for bidirectional KL is $59.8$, and reverse KL is $56.9$. Larger $\lambda$ lowers R@1 for every direction. Details in Supp. \cref{supp_sec:ablation}

\noindent\textbf{Hubness correction and delta consistency.}
We evaluate the contributions of hubness correction and DCR to post-hoc reranking. The base model reaches $60$ R@1. Hubness correction raises it to $60.35$. Applying DCR further raises R@1 to $62.29$. Overall, the two post-hoc steps improve R@1 by $2.3$ points. We show the gains of Hubness and Hubness+DCR at all patch budget ($M$) in Supp. \cref{supp_sec:rerank}.

\section{Conclusion}
We studied composed document image retrieval and introduced CDocIR, the first benchmark for this setting. Evaluating existing methods highlighted the complementary roles of the reference image and modification text, as well as limitations of global composition methods. These findings motivated EditPointer, a strong baseline that predicts text-conditioned post-edit patch features and uses an edit gate to focus matching on patches expected to change. With frozen CLIP encoders and 1.84M trainable parameters, EditPointer outperforms the evaluated trained CIR methods and zero-shot MLLMs. Its gate also supports sparse scoring and post-hoc reranking. \textbf{Limitations and Future Work.} EditPointer's patch-level scoring is more costly than global embedding comparison. Edit-guided sparse scoring reduces this overhead, and further improving matching efficiency is a direction for future work. Like existing CIR methods, EditPointer processes each query independently. Supporting users who refine a request after seeing the results would require updating the predicted edits across rounds. Finally, CDocIR evaluates single-page documents. Extending the benchmark would allow us to evaluate retrieval when the requested changes span multiple pages.

\section*{LLM Usage Statement}
\noindent\textbf{Evaluation.} Claude Opus 5.5 is the judge in the candidate-level audit (Supp.~\ref{supp_sec:audit}). Some baselines use LLMs or VLMs by design: CIReVL (with Qwen3-8B in place of GPT-3.5-turbo), G-MIXER (Qwen2.5-VL-7B captions), and the zero-shot VLM embedders.
\noindent\textbf{Code and writing.} We used Claude Code (Claude Opus 4.8 to 5.5) to write and debug code, edit the text in main paper and in the supplementary material.

{
    \small
    \bibliographystyle{ieeenat_fullname}
    \bibliography{main}
}
\newpage
\clearpage
\setcounter{page}{1}
\maketitlesupplementary
\appendix

This supplementary material provides additional details on the CDocIR benchmark and additional analysis of EditPointer. We show: (1) the generation pipeline and the full list of edit operators (Sec.~\ref{supp_sec:pipeline}), (2) an analysis of benchmark difficulty, the gallery design, and a comparison with prior CIR benchmarks (Sec.~\ref{sec:bench_analysis}), (3) the per-class results of the candidate-level audit (Sec.~\ref{supp_sec:audit}), (4) a quantitative evaluation of how well the edit gate $\delta$ localizes the reference--target change (Sec.~\ref{app:delta-localization}), (5) the full ablation of the relative-score weight $\beta$ and the edit anchor (Sec.~\ref{supp_sec:ablation}), (6) post-hoc reranking using offline training-query hubness statistics across patch budgets $M$ (Sec.~\ref{supp_sec:rerank}), and (7) the inference cost of EditPointer compared with the baselines (Sec.~\ref{supp_sec:efficiency}).

\section{Generation Pipeline and Edit Operators}
\label{supp_sec:pipeline}
In the main text (Sec.~\ref{sec:pipeline}), we generate CDocIR by applying edit operators to source documents with structured HTML. Fig.~\ref{fig:pipeline} shows the full pipeline. Source documents from three public corpora are converted to HTML and checked against a per-class content contract. Each triplet then applies a random subset of compatible operators, and the reference and target are rendered as images. A quality check drops edits that are not visible, and Qwen3-VL-235B writes the modification text from both images and the list of applied edits. Finally, an LLM judge audits each test query against its same-source candidates (Sec.~\ref{supp_sec:audit}).

Table~\ref{tab:ops} summarizes the $141$ edit operators per class. Structural edits form the largest group ($85$ operators), followed by style ($35$) and content ($18$) edits. \texttt{resume} has the most operators ($44$) and also applies the most per triplet ($8.99$). Table~\ref{tab:ops_list} lists every operator, grouped by class and edit type.

\begin{table}[H]
  \centering
  \small
  \caption{\textbf{Edit operators per class.} Here the ``\# ops" counts distinct operators and the ``ops/triplet"  is the mean number applied per triplet.  The last four columns count distinct operators of each edit type. The All row counts operators shared across classes (\eg\ \texttt{add\_watermark}) once; \texttt{redact\_body} is a content edit in \texttt{edgar} and a style edit in \texttt{email}, so it appears under both. The full list is in \Cref{tab:ops_list}.}
  \setlength{\tabcolsep}{4pt}
  \resizebox{\columnwidth}{!}{%
  \begin{tabular}{lrrrrrr}
    \toprule
    Class & \# ops & ops/triplet & Content & Style & Structural & Mixed \\
    \midrule
    \rowcolor{lightgray!45} \texttt{edgar} & 32 & 5.40 & 6 & 9 & 17 & -- \\
    \texttt{email} & 26 & 5.55 & 2 & 6 & 18 & -- \\
    \rowcolor{lightgray!45}\texttt{letter} & 30 & 6.66 & 6 & 9 & 15 & -- \\
    \texttt{memo} & 26 & 6.23 & 1 & 7 & 18 & -- \\
    \rowcolor{lightgray!45}\texttt{resume} & 44 & 8.99 & 5 & 11 & 24 & 4 \\
    \midrule
    All & 141 & 6.40 & 18 & 35 & 85 & 4 \\
    \bottomrule
  \end{tabular}}
  \label{tab:ops}
\end{table}

\begin{table*}[t]
  \centering
  \footnotesize
  \caption{Full list of edit operators per class, grouped by edit type (alphabetical within each group).}
  \begin{tabular}{llp{0.80\textwidth}}
    \toprule
    \textbf{Class} & \textbf{Edit type} & \textbf{Operators} \\
    \midrule
    \multirow{10}{*}{\texttt{edgar}} & Content & \raggedright \texttt{redact\_body}, \texttt{redact\_table\_numbers}, \texttt{rename\_registrant}, \texttt{restate\_fiscal\_year}, \texttt{rewrite\_paragraph}, \texttt{scale\_table\_numbers} \tabularnewline
    \addlinespace[\normalbaselineskip]
     & Style & \raggedright \texttt{bold\_phrase}, \texttt{bold\_table\_row}, \texttt{box\_paragraph}, \texttt{box\_section}, \texttt{highlight\_paragraph}, \texttt{highlight\_phrase}, \texttt{highlight\_table\_row}, \texttt{resize\_figure}, \texttt{shade\_table\_column} \tabularnewline
    \addlinespace[\normalbaselineskip]
     & Structural & \raggedright \texttt{add\_footer}, \texttt{add\_forward\_looking\_disclaimer}, \texttt{add\_multiple\_table\_rows}, \texttt{add\_risk\_factors\_block}, \texttt{add\_section\_heading}, \texttt{add\_table\_row}, \texttt{drop\_figure}, \texttt{drop\_multiple\_table\_rows}, \texttt{drop\_paragraph}, \texttt{drop\_section\_block}, \texttt{drop\_table}, \texttt{drop\_table\_row}, \texttt{move\_figure\_down}, \texttt{move\_figure\_up}, \texttt{move\_paragraph}, \texttt{move\_table}, \texttt{paragraph\_to\_bullets} \tabularnewline
    \midrule
    \multirow{11}{*}{\texttt{email}} & Content & \raggedright \texttt{replace\_forwarded\_body}, \texttt{rewrite\_all\_body\_paragraphs} \tabularnewline
    \addlinespace[\normalbaselineskip]
     & Style & \raggedright \texttt{add\_importance\_flag}, \texttt{bold\_header\_labels}, \texttt{highlight\_body\_span}, \texttt{redact\_body}, \texttt{redact\_email\_addresses}, \texttt{two\_column\_header} \tabularnewline
    \addlinespace[\normalbaselineskip]
     & Structural & \raggedright \texttt{add\_attachments\_row}, \texttt{add\_classification\_banner}, \texttt{add\_disclaimer\_footer}, \texttt{add\_email\_banner}, \texttt{add\_forwarded\_thread}, \texttt{add\_multiple\_forwarded\_layers}, \texttt{add\_one\_body\_paragraph}, \texttt{add\_priority\_row}, \texttt{add\_signature\_block}, \texttt{collapse\_body\_to\_terse\_reply}, \texttt{convert\_body\_to\_bullets}, \texttt{delete\_body\_paragraph}, \texttt{move\_forwarded\_above\_body}, \texttt{move\_signature\_to\_top}, \texttt{remove\_email\_banner}, \texttt{remove\_forwarded\_thread}, \texttt{replace\_forwarded\_thread}, \texttt{replace\_signature\_block} \tabularnewline
    \midrule
    \multirow{12}{*}{\texttt{letter}} & Content & \raggedright \texttt{change\_signoff}, \texttt{rename\_recipient\_consistent}, \texttt{replace\_recipient\_block}, \texttt{replace\_recipient\_name}, \texttt{rewrite\_all\_body\_paragraphs}, \texttt{rewrite\_subject\_line} \tabularnewline
    \addlinespace[\normalbaselineskip]
     & Style & \raggedright \texttt{add\_logo\_seal}, \texttt{add\_margin\_annotation}, \texttt{add\_received\_stamp}, \texttt{add\_redaction\_bars}, \texttt{add\_signature\_image}, \texttt{add\_watermark}, \texttt{handwritten\_annotation}, \texttt{highlight\_paragraph}, \texttt{move\_signature\_left} \tabularnewline
    \addlinespace[\normalbaselineskip]
     & Structural & \raggedright \texttt{add\_classification\_banner}, \texttt{add\_delivery\_stamp}, \texttt{add\_enclosures\_list}, \texttt{add\_letterhead}, \texttt{add\_numbered\_clauses}, \texttt{add\_one\_paragraph}, \texttt{add\_postscript}, \texttt{add\_reference\_line}, \texttt{add\_revision\_banner}, \texttt{convert\_paragraph\_to\_bullets}, \texttt{delete\_paragraph}, \texttt{expand\_cc\_list\_large}, \texttt{move\_date\_below\_recipient}, \texttt{remove\_letterhead}, \texttt{replace\_signature\_block\_fully} \tabularnewline
    \midrule
    \multirow{10}{*}{\texttt{memo}} & Content & \raggedright \texttt{rewrite\_all\_body\_paragraphs} \tabularnewline
    \addlinespace[\normalbaselineskip]
     & Style & \raggedright \texttt{add\_logo\_seal}, \texttt{add\_margin\_annotation}, \texttt{add\_received\_stamp}, \texttt{add\_redaction\_bars}, \texttt{add\_watermark}, \texttt{bold\_header\_labels}, \texttt{handwritten\_subject\_annotation} \tabularnewline
    \addlinespace[\normalbaselineskip]
     & Structural & \raggedright \texttt{add\_action\_items\_section}, \texttt{add\_attachments\_list}, \texttt{add\_body\_section}, \texttt{add\_classification\_banner}, \texttt{add\_executive\_summary\_box}, \texttt{add\_internal\_routing\_header}, \texttt{add\_memo\_letterhead}, \texttt{add\_one\_paragraph}, \texttt{add\_revision\_banner}, \texttt{add\_route\_stamps}, \texttt{add\_routing\_slip}, \texttt{convert\_paragraph\_to\_bullets}, \texttt{delete\_paragraph}, \texttt{expand\_cc\_list\_large}, \texttt{move\_cc\_above\_body}, \texttt{remove\_memo\_letterhead}, \texttt{remove\_memo\_title}, \texttt{triple\_attachments\_count} \tabularnewline
    \midrule
    \multirow{18}{*}{\texttt{resume}} & Content & \raggedright \texttt{extend\_current\_to\_date}, \texttt{swap\_company\_name}, \texttt{truncate\_summary}, \texttt{tweak\_bullet\_metric}, \texttt{update\_recent\_job\_title} \tabularnewline
    \addlinespace[\normalbaselineskip]
     & Style & \raggedright \texttt{accent\_section\_header\_bars}, \texttt{bold\_candidate\_name}, \texttt{bold\_company\_names}, \texttt{bold\_first\_phrase\_of\_bullets}, \texttt{highlight\_highlights\_background}, \texttt{highlight\_recent\_job}, \texttt{highlight\_summary\_box}, \texttt{italicize\_job\_titles}, \texttt{recolor\_headers\_and\_name}, \texttt{underline\_section\_headers}, \texttt{uppercase\_section\_titles} \tabularnewline
    \addlinespace[\normalbaselineskip]
     & Structural & \raggedright \texttt{add\_affiliations}, \texttt{add\_bullet\_to\_recent\_job}, \texttt{add\_certifications}, \texttt{add\_extra\_job\_entry}, \texttt{add\_languages}, \texttt{add\_second\_degree}, \texttt{add\_skill\_to\_highlights}, \texttt{drop\_accomplishments}, \texttt{drop\_certifications\_section}, \texttt{drop\_extra\_education}, \texttt{drop\_middle\_job}, \texttt{drop\_oldest\_job}, \texttt{drop\_oldest\_job\_bullets}, \texttt{drop\_one\_skill}, \texttt{drop\_one\_skill\_column}, \texttt{drop\_summary}, \texttt{education\_above\_experience}, \texttt{flatten\_twocol\_skills}, \texttt{halve\_highlights}, \texttt{redistribute\_twocol\_skills}, \texttt{skills\_to\_top}, \texttt{swap\_summary\_and\_highlights}, \texttt{swap\_twocol\_columns}, \texttt{truncate\_recent\_job\_bullets} \tabularnewline
    \addlinespace[\normalbaselineskip]
     & Mixed & \raggedright \texttt{add\_cert\_and\_mention\_in\_summary}, \texttt{add\_recent\_job\_and\_extend\_summary}, \texttt{add\_skill\_and\_use\_in\_experience}, \texttt{align\_job\_title\_with\_summary} \tabularnewline
    \bottomrule
  \end{tabular}
  \label{tab:ops_list}
\end{table*}

\section{Benchmark Analysis}
\label{sec:bench_analysis}
In this section, we analyze what makes CDocIR difficult and how it differs from prior composed retrieval benchmarks.

\textbf{Difficulty across classes.} Not all classes are equally hard. To quantify this, we compute a \emph{margin} for each query: the cosine similarity between the reference and its own target minus the similarity to the nearest \emph{other} target in the gallery, both in a frozen Qwen3-VL-8B embedding space. A small margin means that the target has a near-identical look-alike. The margin varies from $0.03$ (\texttt{edgar}) to $0.08$ (\texttt{resume}) and follows the per-class retrieval performance of the baselines (Tab.~\ref{tab:perclass}). The low-margin classes, \texttt{edgar} ($0.03$) and \texttt{memo} ($0.04$), are therefore where localizing the edit matters most.

\textbf{Gallery design.} The test gallery contains $9{,}484$ images: $2{,}371$ targets, one per test query, and $7{,}113$ distractors, three per reference. Each distractor applies a different subset of edits to the same source document. These distractors are generated only for validation and test and are not used to train EditPointer or any baseline. The gallery therefore evaluates whether a retriever can distinguish same-source edits without being trained against sibling distractors. Matching the document template alone is insufficient; the retriever must identify the edit described by the modification text. The query's reference image is not included in the gallery.

\textbf{Comparison with prior benchmarks.} Table~\ref{tab:comparison} compares CDocIR with existing composed retrieval benchmarks. CDocIR is the first CIR benchmark for document images. Two of its design choices have precedents outside documents: CSS~\cite{tirg} builds each target by applying a controlled edit to a reference, and CIRR~\cite{cirr} collects texts that separate the target from visually similar images. CDocIR applies a controlled operator set to real documents, pairs the edits with free-form text, and fills the gallery with other edited versions of the same source document.

\section{Candidate-level Audit}
\label{supp_sec:audit}
In the main text (Sec.~\ref{sec:pipeline}), we audit whether the modification text identifies the target among its siblings. Table~\ref{tab:audit} gives the results per class.

\textbf{Experimental Setup.} For each test query, the MLLM judge sees the reference, the modification text, and the target with its three siblings in a random order that does not reveal the target. After checking each candidate against the described changes, it names the single candidate that best matches the text.

\textbf{Results.} As shown in Tab.~\ref{tab:audit}, the judge picks the target in $97.2\%$ of queries. Every class is above $93\%$ (lowest: \texttt{email}, $93.5\%$). This is a four-way choice among candidates from the same source, not a bound on retrieval from the full gallery.

\begin{table}[t]
\centering\small
\caption{\textbf{Comparison with prior CIR benchmarks.} Counts are for the
test split (FIQ: validation, its standard protocol, with one gallery per
category; ViDoRe: one corpus per task). CDocIR has $22{,}925$ triplets in total.}
\label{tab:comparison}
\setlength{\tabcolsep}{3pt}
\resizebox{\columnwidth}{!}{%
\begin{tabular}{lcccccc}
\toprule
 & \textbf{CSS} & \textbf{CIRR} & \textbf{FIQ} & \textbf{CIRCO} & \textbf{ViDoRe} & \textbf{CDocIR} \\
\midrule
Domain                  & Synthetic & Natural & Fashion & Natural & Document & Document \\
Task                    & CIR & CIR & CIR & CIR & Retrieval & CIR \\
Target edits ref.  & \cmark & \xmark & \xmark & \xmark & --- & \cmark \\
Controlled edits        & \cmark & \xmark & \xmark & \xmark & --- & \cmark \\
Free-form text          & \xmark & \cmark & \cmark & \cmark & \cmark & \cmark \\
Similar negatives  & \cmark & \cmark & \xmark & \xmark & \xmark & \cmark \\
Test queries            & 16K & 4{,}148 & 6{,}016 & 800 & 3{,}943 & 2{,}371 \\
Test gallery            & --- & 2{,}316 & 3.8--6.3K & 123K & 70--1K & 9{,}484 \\
\bottomrule
\end{tabular}}
\end{table}

\section{Quantitative Evaluation of the Edit Gate}
\label{app:delta-localization}
In the main text (\cref{fig:viz}), we show that the edit gate $\delta$ \cref{eq:delta}) concentrates on the regions where the reference and target differ. Here we measure this on the full test split. Since documents of the same class have similar layouts, we also test whether $\delta$ is specific to each document, or highlights the same regions on every page of its class.

\textbf{Experimental Setup.} We evaluate $\delta$ on all $2{,}371$ test queries. As ground truth, we use the pixel-difference map $p$ (\cref{eq:pixmask}), computed for each test pair with a Gaussian blur of radius $1.5$. This map marks every visible change between the reference and target, including edits that the text does not mention. We therefore measure how well $\delta$ localizes the full reference--target change, not only the edits named in the text. Most of our metrics need a binary changed region. For these, we keep a fixed fraction $f$ of the patches, the top $k_f=\lfloor fL\rfloor$ by $p$, as the changed region $\mathcal{M}_f$. This keeps the chance level the same for every query. We use $f=0.20$ unless stated otherwise, which gives $156$ of the $784$ patches, or $19.90\%$ of the page.
\begin{equation}
  \mathcal{M}_f = \operatorname{Top}_{k_f}(p),
  \qquad k_f=\lfloor fL\rfloor .
  \label{eq:localization-mask}
\end{equation}
\textbf{Metrics.} We compute each metric per query and average over queries:
\begin{align}
  \text{Mass}       &= \sum_{i\in\mathcal{M}_f}\delta_i, \\
  \text{Pointing}   &= \mathbb{1}\!\left[\arg\max_i\delta_i
                              \in\mathcal{M}_f\right], \\
  \text{IoU@}f      &= \frac{|\operatorname{Top}_{k_f}(\delta)
                              \cap\mathcal{M}_f|}
                             {|\operatorname{Top}_{k_f}(\delta)
                              \cup\mathcal{M}_f|}.
\end{align}
Mass measures how much of the gate falls on the edit, pointing tests only the peak, and IoU tests a thresholded region. We also report AUPRC, which ranks the patches by $\delta$ and measures how early the patches of $\mathcal{M}_f$ appear. Unlike IoU, it scores every size of the predicted region, not only $k_f$. Finally, Spearman's $\rho$ measures whether patches with a larger pixel difference $p$ also receive a larger $\delta$. It uses $p$ directly, so it needs no binary region.

\textbf{Controls.} We compare $\delta$ with three controls. The \emph{uniform} control gives every patch the weight $1/L$. Since all patches tie, its pointing and IoU are their expected values when ties are broken at random, its AUPRC is the share of patches in $\mathcal{M}_f$, and its $\rho$ is undefined. The \emph{random} control draws an independent $\mathrm{U}(0,1)$ score for each patch and normalizes the scores to sum to one. The \emph{shuffled-$\delta$} control gives each query the $\delta$ predicted for another query of the same class. It is a real $\delta$ map, so it is as concentrated as $\delta$ and follows the typical layout of the class, but it comes from a different document. Since it changes the reference and the text together, this control cannot tell whether $\delta$ relies on the reference or on the text. We average the random and shuffled-$\delta$ controls over $100$ draws. We report $95\%$ confidence intervals from $2{,}000$ bootstrap resamples of the test queries. For gains over a control, $\delta$ and the control are scored on the same resampled queries.

\begin{table}[t]
  \centering
  \small
  \caption{\textbf{Candidate-level audit} (\% of test queries). Picks target: the judge's single best match among the target and its three siblings is the target (chance: $25\%$).}
  \begin{tabular}{lrr}
    \toprule
    Class & $n$ & Picks target \\
    \midrule
     \texttt{edgar}  & 438 & 95.7 \\
     \texttt{email}  & 414 & 93.5 \\
     \texttt{letter} & 733 & 99.6 \\
     \texttt{memo}   & 538 & 99.1 \\
     \texttt{resume} & 248 & 95.2 \\
    \midrule
     All & 2{,}371 & 97.2 \\
    \bottomrule
  \end{tabular}
  \label{tab:audit}
\end{table}

\textbf{Results.} As shown in ~\Cref{tab:delta-localization}, $\delta$ places $31.22\%$ of its mass on a region that covers $19.90\%$ of the page. It raises IoU from $11.08\%$ for random maps to $26.18\%$, and AUPRC from $20.53\%$ to $39.73\%$. Its rank correlation with $p$ is $\rho=0.503$. Crucially, $\delta$ also outperforms shuffled $\delta$ on every metric: $+5.07$ mass [4.77, 5.38], $+7.74$ pointing [5.97, 9.50], $+8.45$ IoU [8.08, 8.85], $+10.07$ AUPRC [9.63, 10.53], and $+0.165$ in $\rho$ [0.161, 0.170]. Since shuffled $\delta$ keeps the class-level spatial structure, $\delta$ localizes the change in each document, not only where edits usually land in its class.

\begin{table*}[t]
  \centering
  \small
    \caption{\textbf{Edit-gate localization on the test split}. The edit region is the $20\%$ of patches ($156$ of $784$) with the largest pixel difference between the reference and the target (Eq.~\ref{eq:localization-mask}). Uniform gives every patch the same score, so its $\rho$ is undefined. Random gives each patch an independent random score. Shuffled $\delta$ gives each query the $\delta$ of another query from the same class. Values are means over queries, with $95\%$ confidence intervals in brackets. Predicted $\delta$ beats shuffled $\delta$ on every metric, so the gate is specific to each document.}
  \setlength{\tabcolsep}{4.5pt}
  \renewcommand{\arraystretch}{1.12}
  \begin{tabular}{lccccc}
    \toprule
    Patch scores
      & Mass (\%)$\uparrow$
      & Pointing (\%)$\uparrow$
      & IoU@20 (\%)$\uparrow$
      & AUPRC (\%)$\uparrow$
      & Spearman $\rho\uparrow$ \\
    \midrule
    \rowcolor{lightgray!45} Uniform
      & 19.90
      & 19.90
      & 11.08
      & 19.90
      & -- \\
     Random
      & 19.90 [19.89, 19.90]
      & 19.99 [19.84, 20.14]
      & 11.08 [11.07, 11.08]
      & 20.53 [20.53, 20.54]
      & 0.000 [$-0.000$, 0.000] \\
    \rowcolor{lightgray!45} Shuffled $\delta$
      & 26.15 [25.96, 26.34]
      & 23.64 [23.01, 24.28]
      & 17.73 [17.59, 17.87]
      & 29.65 [29.47, 29.83]
      & 0.338 [0.332, 0.343] \\
    \midrule
    \rowcolor{orange!35} Predicted $\delta$
      & \textbf{31.22} [30.85, 31.60]
      & \textbf{31.38} [29.52, 33.28]
      & \textbf{26.18} [25.77, 26.61]
      & \textbf{39.73} [39.22, 40.22]
      & \textbf{0.503} [0.498, 0.508] \\
    \bottomrule
  \end{tabular}
  \label{tab:delta-localization}
\end{table*}

\textbf{Per-class results.} \Cref{tab:delta-perclass} shows the results by class. \texttt{email} has the highest mass ($36.64$) and IoU ($31.49$), and \texttt{letter} has the best pointing ($41.47$). On \texttt{edgar}, pointing ($12.79$) is below the $19.90$ of random, so its single peak is unreliable. However, its mass, IoU, AUPRC, and $\rho$ all remain above random, so $\delta$ still covers the edited region on \texttt{edgar} pages.


\begin{table}[t]
  \centering
  \small
  \caption{\textbf{Mask-fraction sensitivity.} All entries are percentages. The ordering between $\delta$, shuffled-$\delta$, and random controls is stable from 10\% to 30\%.}
  \renewcommand{\arraystretch}{1.05}
  \begin{tabular}{clrrrr}
    \toprule
    Mask & Patch scores & Mass & Point. & IoU & AUPRC \\
    \midrule
    \multirow{3}{*}{10\%} & \cellcolor{lightgray!45} Random & \cellcolor{lightgray!45}9.95 & \cellcolor{lightgray!45}9.97 & \cellcolor{lightgray!45}5.26 & \cellcolor{lightgray!45}10.66 \\
         & Shuffled $\delta$ & 13.71 & 14.41 & 8.34 & 16.39 \\
     & \cellcolor{orange!35}$\delta$ & \cellcolor{orange!35}17.33 & \cellcolor{orange!35}23.03 & \cellcolor{orange!35}14.14 & \cellcolor{orange!35}24.70 \\
    \midrule
    \multirow{3}{*}{20\%} & \cellcolor{lightgray!45}Random & \cellcolor{lightgray!45}19.90 & \cellcolor{lightgray!45}19.99 & \cellcolor{lightgray!45}11.08 & \cellcolor{lightgray!45}20.53 \\
         & Shuffled $\delta$ & 26.15 & 23.64 & 17.73 & 29.65 \\
     & \cellcolor{orange!35}$\delta$ & \cellcolor{orange!35}31.22 & \cellcolor{orange!35}31.38 & \cellcolor{orange!35}26.18 & \cellcolor{orange!35}39.73 \\
    \midrule
    \multirow{3}{*}{30\%} & \cellcolor{lightgray!45}Random & \cellcolor{lightgray!45}29.97 & \cellcolor{lightgray!45}30.02 & \cellcolor{lightgray!45}17.65 & \cellcolor{lightgray!45}30.53 \\
         & Shuffled $\delta$ & 37.92 & 32.45 & 27.71 & 41.86 \\
     & \cellcolor{orange!35}$\delta$ & \cellcolor{orange!35}43.24 & \cellcolor{orange!35}38.34 & \cellcolor{orange!35}37.33 & \cellcolor{orange!35}51.70 \\
    \bottomrule
  \end{tabular}
  \label{tab:delta-sensitivity}
\end{table}

\begin{table}[t]
  \centering
  \small
  \caption{\textbf{Per-class localization for $\delta$ at the 20\% mask
  fraction.} Mass, pointing, IoU, and AUPRC are percentages. Letter has the
  strongest peak localization, while Edgar's below-chance pointing score
  indicates that its single maximum is unreliable even though its regional
  overlap and full-map correlation remain above random.}
  \setlength{\tabcolsep}{4pt}
  \renewcommand{\arraystretch}{1.05}
  \resizebox{\columnwidth}{!}{%
  \begin{tabular}{lrrrrrr}
    \toprule
    Class & $n$ & Mass & Point. & IoU & AUPRC & $\rho$ \\
    \midrule
     \rowcolor{lightgray!45} Edgar  & 438 & 22.47 & 12.79 & 21.70 & 32.47 & 0.456 \\
     Email  & 414 & 36.64 & 33.09 & 31.49 & 45.65 & 0.511 \\
     \rowcolor{lightgray!45} Letter & 733 & 33.64 & 41.47 & 27.69 & 42.38 & 0.492 \\
      Memo   & 538 & 32.34 & 31.04 & 26.88 & 40.71 & 0.504 \\
     \rowcolor{lightgray!45}Resume & 248 & 28.06 & 32.26 & 19.28 & 32.67 & 0.603 \\
    \bottomrule
  \end{tabular}}
  \label{tab:delta-perclass}
\end{table}

\section{Ablation of Relative Score and Edit Anchor}
\label{supp_sec:ablation}
In the main text (\Cref{fig:combined_plots} a, c), we ablate the relative-score weight $\beta$ (\cref{eq:relative-score}) and the edit anchor (\cref{eq:loss}). \Cref{tab:ablation} gives the full results, including R@5 and R@10.

\textbf{Experimental Setup.} Every run uses the training hyperparameters of the main paper (batch size $128$, $10$ epochs) and changes one setting at a time. The exception is the run without the anchor, which we train for $25$ epochs due to its slower convergence. We select the epoch of each run on the validation gallery and evaluate the test set.

\textbf{Relative-score weight.} With forward KL and $\lambda=0.3$, R@1 rises from $49.77$ at $\beta=0$ to $60.06$ at $\beta=0.3$ and falls for larger $\beta$. R@5 and R@10 change little ($91.65\!\to\!89.71$ and $94.56\!\to\!93.42$). This suggests that the relative term mainly helps separate the target from other high-ranking candidates. Validation R@1 is also highest at $\beta=0.3$ ($61.97$), so we use $\beta=0.3$.

\textbf{Edit anchor.}  Removing the anchor ($\lambda=0$) lowers R@1 from $60.06$ to $52.51$. Forward KL gives the highest test R@1 at every $\lambda$, although bidirectional KL is within $0.3$ at $\lambda=0.3$ and $\lambda=0.5$. We use forward KL, which needs no reverse term. Larger $\lambda$ lowers R@1 for every direction, and validation R@1 is also highest at $\lambda=0.3$, so we use $\lambda=0.3$.

\begin{table}[t]
  \centering
  \small
  \caption{\textbf{Ablations of the relative-score weight and the edit anchor} (test, $9{,}484$ gallery). Each block varies one setting. The $\beta=0.3$, forward-KL, $\lambda=0.3$ row is the full model.}
  \setlength{\tabcolsep}{5pt}
  \renewcommand{\arraystretch}{1.05}
  \resizebox{\columnwidth}{!}{%
  \begin{tabular}{llrrr}
    \toprule
    Variant & Value & R@1 & R@5 & R@10 \\
    \midrule
    \multicolumn{5}{l}{\emph{Relative-score weight} (forward KL, $\lambda=0.3$)}\\
     \quad $\beta$ (no relative term) & 0.0 & 49.77 & 91.65 & 94.56 \\
    \quad $\beta$             & 0.1 & 53.18 & 91.69 & 94.73 \\
    \quad $\beta$             & 0.2 & 57.95 & 90.38 & 93.93 \\
    \quad \textbf{$\beta$}    & \textbf{0.3} & \textbf{60.06} & 89.71 & 93.42 \\
     \quad $\beta$             & 0.5 & 56.64 & 90.30 & 94.35 \\
     \quad $\beta$             & 0.7 & 53.18 & 90.13 & 94.14 \\
    \midrule
     \multicolumn{5}{l}{\emph{Edit anchor} ($\beta=0.3$)}\\
     \quad no anchor         & $\lambda=0$ & 52.51 & 89.08 & 93.42 \\
     \midrule
     \quad \textbf{forward KL} & \textbf{0.3} & \textbf{60.06} & 89.71 & 93.42 \\
     \quad forward KL        & 0.5 & 58.20 & 84.86 & 90.47 \\
     \quad forward KL        & 0.7 & 56.47 & 87.47 & 91.82 \\
     \midrule
     \quad reverse KL        & 0.3 & 56.85 & 88.23 & 92.58 \\
     \quad reverse KL        & 0.5 & 55.88 & 80.85 & 87.18 \\
     \quad reverse KL        & 0.7 & 55.67 & 83.09 & 88.78 \\
     \midrule
     \quad bidirectional KL  & 0.3 & 59.76 & 87.77 & 92.37 \\
     \quad bidirectional KL  & 0.5 & 58.16 & 84.86 & 90.17 \\
     \quad bidirectional KL  & 0.7 & 54.41 & 81.86 & 88.06 \\
    \bottomrule
  \end{tabular}}
  \label{tab:ablation}
\end{table}

\section{Post-hoc Reranking across Patch Budgets}
\label{supp_sec:rerank}
In the main text (\cref{fig:combined_plots} b), we apply hubness correction (\cref{eq:hubness}) and DCR (\cref{eq:posthoc}) after sparse scoring. \Cref{tab:dcr} gives the numbers behind the figure. This is a post-hoc analysis.

\textbf{Experimental Setup.} The hubness statistic $h_c$ uses all $18{,}285$ training queries, scored offline against the validation or test gallery. No validation or test query is used to compute $h_c$. We select $M$, $k_h$, $\mu$, and the DCR weight $\eta$ on the validation gallery, which gives $M=784$, $k_h=20$, $\mu=0.5$, and $\eta=0.15$ (validation R@1 $64.52$). We freeze them and evaluate test once. DCR reranks the top $K=50$ candidates. The other rows of \Cref{tab:dcr} vary only $M$. All values are on one A10G run. Its dense R@1 ($59.97$) differs from \Cref{tab:main} ($60.06$, L4) by small hardware-dependent numerical variation.

\textbf{Results.} As shown in \Cref{tab:dcr}, hubness correction alone adds $+0.38$ R@1 at $M=784$. DCR then adds $+1.94$, for a total of $+2.32$. DCR improves over hubness correction at every budget ($+1.60$ to $+1.94$).

\begin{table}[bt]
  \centering
  \caption{\textbf{Post-hoc reranking} (R@1, test, A10G). Hubness uses all $18{,}285$ training queries and no validation or test query. We select $M=784$, $k_h=20$, $\mu=0.5$, and $\eta=0.15$ on the validation gallery, freeze them, and evaluate test once. The remaining rows vary only $M$. DCR reranks the top $K=50$ after hubness correction.}
  \begin{tabular}{lrrr}
    \toprule
    Setting & Base & +Hub. & +Hub.+DCR \\
    \midrule
    \multicolumn{4}{l}{\emph{Relative score, $\beta=0.3$}}\\
    $M=784$ & 59.97 & 60.35 & 62.29 \\
    \rowcolor{lightgray!45}$M=512$ & 59.81 & 60.69 & 62.29 \\
    $M=448$ & 59.81 & 60.57 & 62.17 \\
    \rowcolor{lightgray!45}$M=384$ & 59.68 & 60.40 & 62.34 \\
    $M=320$ & 59.13 & 60.48 & 62.13 \\
    \rowcolor{lightgray!45}$M=256$ & 58.88 & 59.97 & 61.66 \\
    $M=192$ & 58.12 & 59.30 & 61.20 \\
    \rowcolor{lightgray!45}$M=128$ & 57.66 & 58.46 & 60.06 \\
    \bottomrule
  \end{tabular}
  \label{tab:dcr}
\end{table}

\section{Inference Efficiency}
\label{supp_sec:efficiency}
\Cref{tab:topm} in the main paper reports the speedup from sparse
scoring on an NVIDIA L4. Here we compare the per-query inference cost
of EditPointer and the baselines on an NVIDIA A10G.

\noindent\textbf{Experimental setup.}
We evaluate each method at batch size one on the CDocIR test gallery
of $9{,}484$ candidates. After 10 warm-up queries, we time each of the
$2{,}371$ test queries once. Timing starts from preprocessed inputs on
the GPU and includes query encoding, composition, gallery search, and
ranking. Gallery representations are computed offline.

\noindent\textbf{Results.}
As shown in \Cref{tab:inference}, dense EditPointer takes
$220.1$\,ms per query and uses $11.6$\,GB of peak GPU memory.
Retaining the top $128$ of $784$ reference patches reduces latency
to $57.3$\,ms and peak memory to $8.8$\,GB, while R@1 decreases
from $60.06$ to $57.74$. This gives a $3.8\times$ speedup over dense
scoring, consistent with the $3.8\times$ speedup on the L4.
At this budget, EditPointer exceeds ConText-CIR by $2.45$ R@1 points
while taking about twice as long per query ($57.3$ vs.\ $28.1$\,ms).

\noindent\textbf{Index size.}
The FP16 patch index stores $784\times512$ values per page, about
$0.8$\,MB per page or $800$\,GB for one million pages. Sparse scoring
prunes reference patches during matching. The gallery index still
stores all $784$ patches per page. For larger collections, a two-stage
system could use global embeddings to shortlist candidates and apply
patch matching only to that shortlist.

\noindent\textbf{Post-hoc reranking cost.}
We compute the hubness statistics $h_c$ once per gallery by scoring
all $18{,}285$ training queries in four shards. Each shard took about
$25$ minutes on one A10G. At inference, hubness correction subtracts
the precomputed $\mu h_c$ from each candidate score before
delta-consistency reranking. The timings in \Cref{tab:inference}
exclude both post-hoc steps.

\begin{table*}[t]
  \centering
  \small
  \caption{\textbf{Inference cost on CDocIR test.} Latency and peak GPU memory are measured on one NVIDIA A10G at batch size one, with a gallery of $9{,}484$ candidates. Each of the $2{,}371$ test queries is timed once after $10$ warm-up queries. ``Q/s" is the inverse of the mean latency. Timing starts from preprocessed inputs on the GPU and covers query encoding, composition, scoring of all candidates, and ranking. Gallery features are encoded offline and kept on the GPU, and peak memory includes them. For EditPointer, this is a $7.6$\,GB FP16 patch index. Neither R@1 nor timing includes post-hoc reranking. All CLIP encoders run in FP32, including EditPointer's. EditPointer runs composition and patch scoring in FP16. SigLIP-2 and GME run in FP16, and  Qwen3-VL in BF16. EditPointer is still the slowest CLIP-based method at every $M$. We omit CIReVL and G-MIXER because their inference cost is dominated by text generation.}
  \label{tab:inference}
  \setlength{\tabcolsep}{7pt}
  \renewcommand{\arraystretch}{1.05}
  \resizebox{0.9\textwidth}{!}{%
    \begin{tabular}{lrrrrr}
      \toprule
      Method & R@1$\uparrow$ & Mean (ms)$\downarrow$
             & $p_{95}$ (ms)$\downarrow$ & Q/s$\uparrow$
             & Peak memory (MB)$\downarrow$ \\
      \midrule
      \multicolumn{6}{l}{\emph{Single-modality and training-free}} \\
      \rowcolor{lightgray!45} \quad text only
        &  0.67 &   5.9 &   6.1 & 168.35 &      635 \\
      \quad image only (CLS)
        & 24.46 &  14.5 &  14.6 &  69.05 &      674 \\
      \rowcolor{lightgray!45} \quad score fusion
        & 30.11 &  20.2 &  20.3 &  49.51 &      674 \\
      \midrule
      \multicolumn{6}{l}{\emph{Zero-shot encoders}} \\
      \rowcolor{lightgray!45}\quad SigLIP-2 SO400M (fusion)
        & 32.69 &  31.2 &  31.3 &  32.01 &  2{,}351 \\
      \quad SigLIP-2 SO400M (image)
        & 24.88 &  27.5 &  27.5 &  36.35 &  2{,}351 \\
      \rowcolor{lightgray!45}\quad GME-Qwen2-VL-7B
        & 36.27 & 151.1 & 158.3 &   6.62 & 15{,}691 \\
      \quad Qwen3-VL-Emb-2B
        & 48.92 &  62.1 &  62.8 &  16.10 &  4{,}348 \\
      \rowcolor{lightgray!45}\quad Qwen3-VL-Emb-8B
        & 52.97 & 122.5 & 122.7 &   8.16 & 16{,}443 \\
      \midrule
      \multicolumn{6}{l}{\emph{Trained global composition}} \\
      \rowcolor{lightgray!45}\quad ConText-CIR
        & 55.29 &  28.1 &  28.3 &  35.54 &      790 \\
      \quad CLIP4Cir (matched)
        & 36.23 &  20.6 &  20.7 &  48.58 &      681 \\
      \rowcolor{lightgray!45}\quad CLIP4Cir (full)
        & 48.50 &  20.6 &  20.7 &  48.56 &      824 \\
      \midrule
      \multicolumn{6}{l}{\emph{EditPointer (patch-level composition)}} \\
      \rowcolor{orange!35}\quad \textbf{Ours} (dense $M=784$)
        & 60.06 & 220.1 & 221.1 &   4.54 & 11{,}598 \\
      \quad \textbf{Ours} (sparse $M=512$)
        & 59.85 & 146.2 & 146.8 &   6.84 & 10{,}434 \\
      \rowcolor{orange!35}\quad \textbf{Ours} (sparse $M=384$)
        & 59.85 & 129.0 & 129.7 &   7.75 &  9{,}887 \\
      \quad \textbf{Ours} (sparse $M=128$)
        & 57.74 &  57.3 &  57.6 &  17.44 &  8{,}790 \\
      \bottomrule
    \end{tabular}%
  }
\end{table*}

\end{document}